%% file: main.tex
\documentclass[10pt,twocolumn,letterpaper]{article}

\usepackage[letterpaper,top=1in,textwidth=6.875in,textheight=8.875in,hcentering]{geometry}
\usepackage{times}
\usepackage[numbers,sort&compress]{natbib}
\usepackage[format=plain,labelformat=simple,labelsep=period,font=small]{caption}
\usepackage{enumitem,etoolbox}
\setlist[itemize]{noitemsep,leftmargin=*,topsep=0em}
\usepackage{amsmath,amssymb,amsfonts}
\usepackage{booktabs}
\usepackage{graphicx}
\usepackage{multirow}
\usepackage{array}
\usepackage{xcolor}
\usepackage{colortbl}
\usepackage{xspace}
\usepackage{microtype}
\usepackage{placeins}
\usepackage{needspace,flushend}

\newcommand{\method}{ChangeVF\xspace}
\newcommand{\lossSSR}{\mathcal{L}_{\mathrm{SSR}}}
\definecolor{firstcolor}{RGB}{255,192,192}
\definecolor{secondcolor}{RGB}{204,229,255}
\definecolor{thirdcolor}{RGB}{204,255,204}
\newcommand{\best}[1]{\cellcolor{firstcolor}\textbf{#1}}
\newcommand{\second}[1]{\cellcolor{secondcolor}\textbf{#1}}
\newcommand{\third}[1]{\cellcolor{thirdcolor}\textbf{#1}}

\DeclareMathOperator*{\ReLU}{ReLU}

\definecolor{linkblue}{rgb}{0.21,0.49,0.74}
\usepackage[breaklinks,colorlinks,allcolors=linkblue]{hyperref}
\hypersetup{
  pdftitle={ChangeVF: Modeling Divergent Source Changes for Infrared-Visible Video Fusion},
  pdfauthor={Jianpu Liu, Yang Yang, Fenglu Zhang, Yue Lang}
}

\title{\bfseries ChangeVF: Modeling Divergent Source Changes\\for Infrared--Visible Video Fusion}

\author{Jianpu Liu$^{1}$ \qquad Yang Yang$^{1}$\thanks{Corresponding author.} \qquad Fenglu Zhang$^{1}$ \qquad Yue Lang$^{2}$\\[3pt]
  $^{1}$Tianjin University \qquad $^{2}$Hebei University of Technology\\[2pt]
  {\small\fontencoding{T1}\selectfont
    \href{mailto:liujianpu@tju.edu.cn}{\nolinkurl{liujianpu@tju.edu.cn}},
    \href{mailto:yang_yang@tju.edu.cn}{\nolinkurl{yang_yang@tju.edu.cn}}}
}

\date{}

\makeatletter
\renewcommand{\@seccntformat}[1]{\csname the#1\endcsname.\ }
\renewcommand{\section}{\@startsection{section}{1}{\z@}
  {-10pt plus -2pt minus -2pt}{7pt}{\normalfont\large\bfseries}}
\renewcommand{\subsection}{\@startsection{subsection}{2}{\z@}
  {-8pt plus -2pt minus -2pt}{5pt}{\normalfont\fontsize{11}{13}\selectfont\bfseries}}
\renewcommand{\subsubsection}{\@startsection{subsubsection}{3}{\z@}
  {-6pt plus -2pt minus -2pt}{3pt}{\normalfont\normalsize\bfseries}}
\makeatother

\renewenvironment{abstract}
  {\centerline{\large\bfseries Abstract}\vspace{12pt}\noindent\itshape\ignorespaces}
  {\par\vspace{12pt}}

\begin{document}
\raggedbottom
\setlength{\textfloatsep}{12pt plus 2pt minus 2pt}
\setlength{\dbltextfloatsep}{12pt plus 2pt minus 2pt}
\setlength{\floatsep}{10pt plus 2pt minus 2pt}
\setlength{\dblfloatsep}{10pt plus 2pt minus 2pt}
\makeatletter
\patchcmd{\@maketitle}{\vskip 2em}{\vskip .12in}{}{}
\g@addto@macro\@maketitle{
\noindent\begin{minipage}{\textwidth}
\captionsetup{hypcap=false}
\centering
\includegraphics[width=\textwidth]{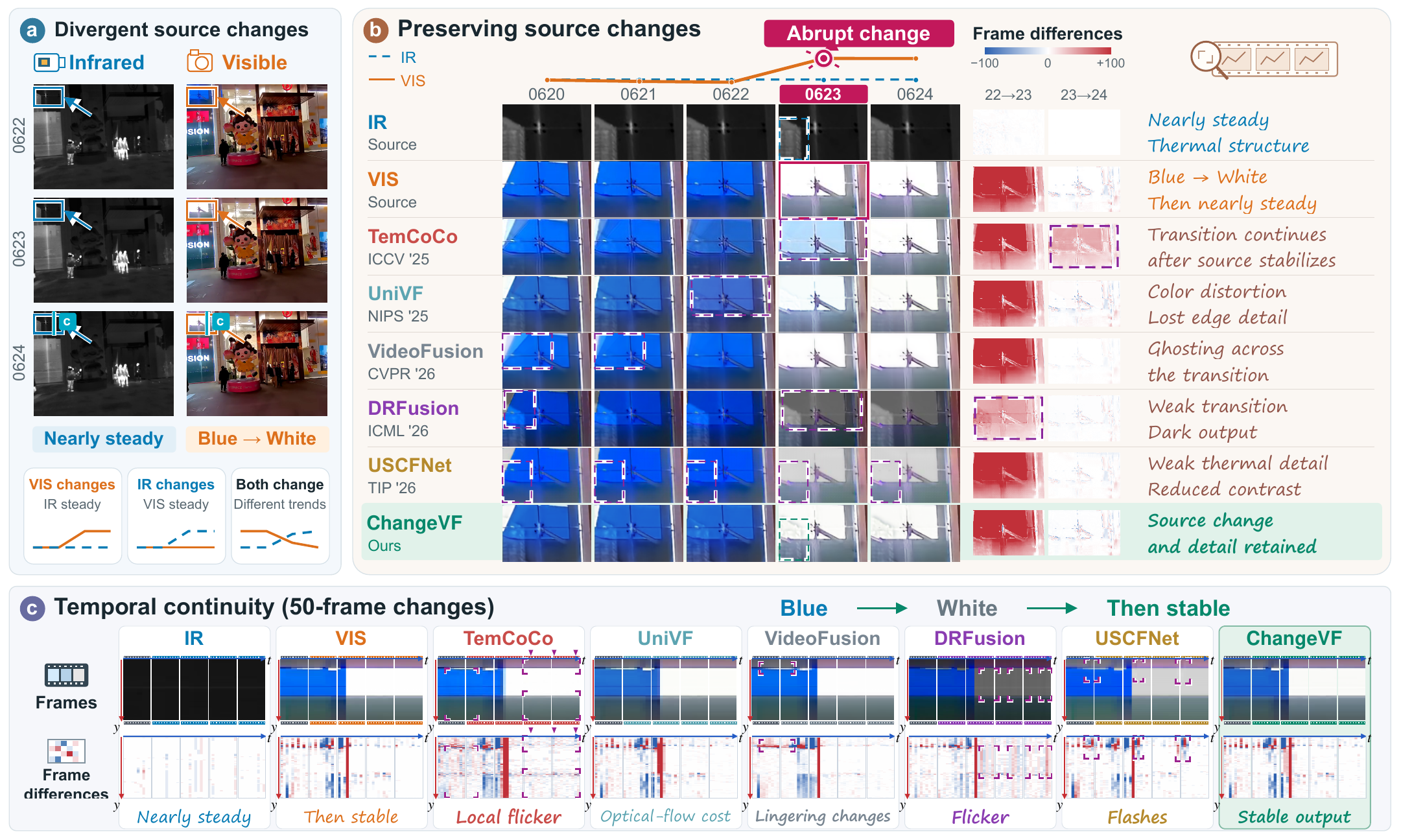}
\captionof{figure}{Video fusion under divergent source changes.}
\label{fig:observation}
\end{minipage}\par\vspace{8pt}
}
\makeatother
\maketitle
\begin{abstract}
Infrared--visible video fusion combines complementary thermal and visual information while maintaining temporal continuity. However, the two sources capture different physical cues of the same scene and can exhibit divergent temporal responses to changes such as illumination variations or thermal-intensity shifts. Imposing temporal consistency without accounting for these differences can suppress genuine changes or retain outdated content. We propose \method to preserve complementary content and its changes in a coherent fused sequence. Our temporal change integration (TCI) relates current content to coarse-scale appearance variations and fine-scale structural variations through gated aggregation and signed attention. For temporal supervision, source-supported regulation (SSR) defines an admissible set from both sources in the velocity--acceleration space. It accommodates source-supported changes while constraining incompatible fluctuations, alongside spatial supervision for content preservation. Experiments on four datasets demonstrate state-of-the-art fusion performance and improved downstream tracking results. The code is available at \mbox{\url{https://github.com/liujianpu/ChangeVF}.}
\end{abstract}

\section{Introduction}
\label{sec:intro}
Infrared--visible fusion combines thermal target contrast with visible texture and color to provide a more informative view of a scene~\cite{liu2025ivifsurvey,liu2022target,liu2023multi}. Most studies address infrared--visible image fusion (IVIF), reconstructing individual image pairs independently~\cite{li2018densefuse,xu2020u2fusion,zhao2023cddfuse}. In practical acquisition, these pairs form continuous video streams, extending the task to infrared--visible video fusion (IVVF)~\cite{ding2026cmvf}. A sequence must preserve both the quality of each fused frame and the temporal coherence of the retained content, since independent frame-wise fusion can produce flicker and unstable target contrast~\cite{zhao2026unified}.

Existing IVVF methods exploit temporal information through optical-flow alignment, cross-frame feature aggregation, and sequence-level constraints~\cite{zhao2026unified,gong2025temcoco,tang2026videofusion}. Recent streaming and historical-guidance approaches incorporate temporal context into successive fusion predictions~\cite{liu2026streaming,li2026drfusion}, while illumination adaptation and uncertainty-guided interaction account for changing source quality~\cite{han2026seq,zhao2026uncertainty}. These approaches improve temporal continuity by establishing cross-frame dependencies and regulating variations across fused frames.

However, infrared and visible sensors capture thermal radiation and reflected visible light, respectively. The same scene region can therefore change in only one modality or exhibit different change magnitudes and directions across modalities (Fig.~\ref{fig:observation}(a)). Under such divergent source changes, stabilizing the current output through strong agreement with neighboring frames or historical states~\cite{gong2025temcoco,tang2026videofusion,li2026drfusion} may retain outdated content or suppress informative source transitions, leading to residual content and weakened changes (Fig.~\ref{fig:observation}(b,c)). Video fusion therefore needs to model source changes alongside current content and regulate the fused response to preserve complementary information while maintaining temporal coherence.

\begin{figure}[t]
\centering
\includegraphics[width=\columnwidth]{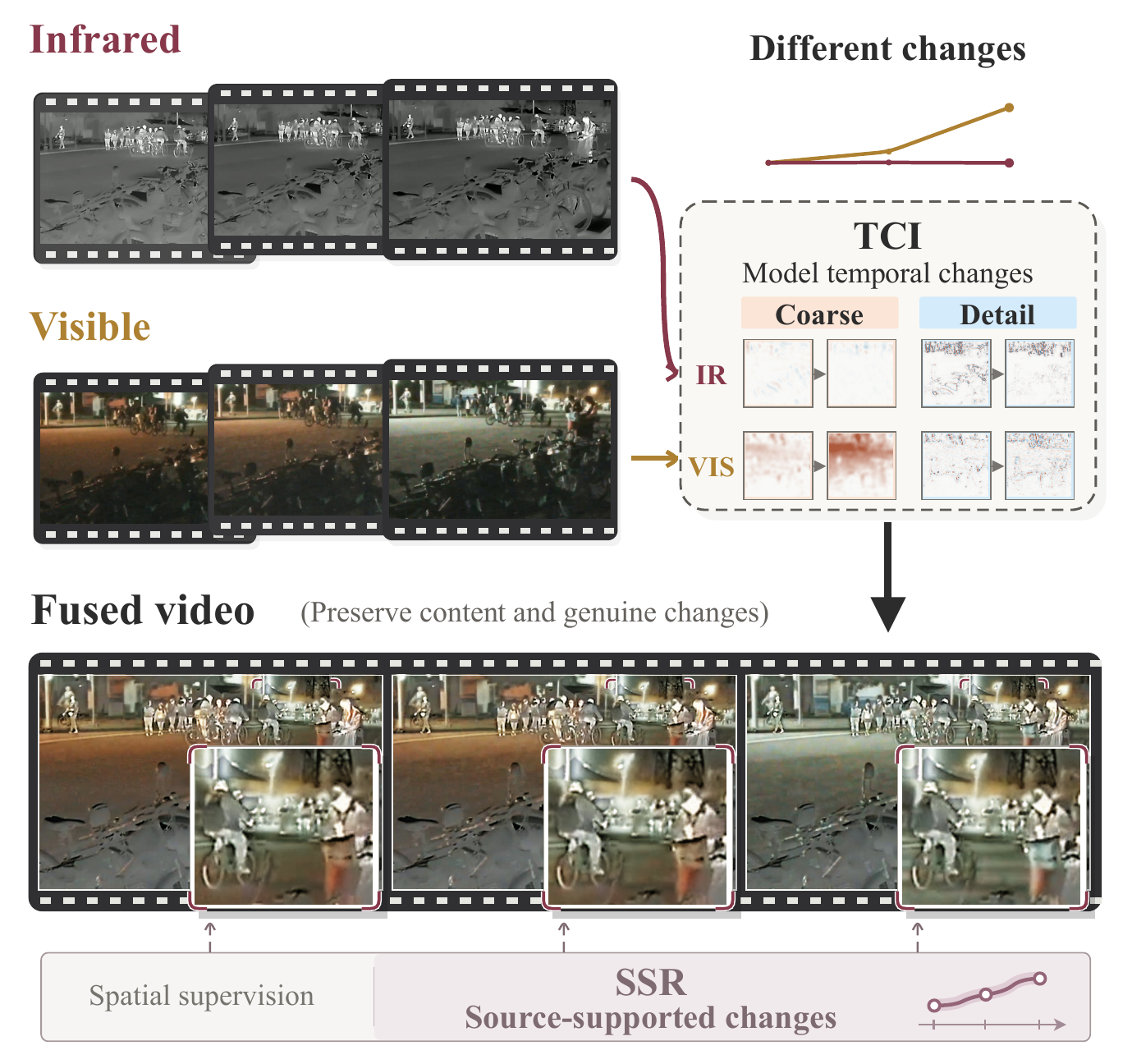}
\caption{Content and its temporal changes. TCI models consecutive coarse and detail changes within each source, while SSR regulates the fused temporal response.}
\label{fig:motivation}
\end{figure}

Accordingly, we propose \method, which models divergent source changes and regulates fused responses to support content preservation and temporal coherence. Our temporal change integration (TCI) module represents coarse-scale appearance variations and fine-scale structural variations. Gated coarse change aggregation (GCCA) exchanges spatial context between adjacent intervals to aggregate coarse changes, while signed detail response attention (SDRA) relates adjacent detail changes to refine current structure. For supervision, source-supported regulation (SSR) jointly constrains the amount of temporal change and its variation across intervals using a response set defined by both sources. Together with spatial losses, these designs support content preservation and temporally coherent changes (Fig.~\ref{fig:motivation}). Our main contributions are summarized below.

\begin{itemize}
\item We identify divergent source changes as a challenge to preserving both complementary content and temporal coherence. We propose \method to model these changes explicitly and regulate the fused response using both sources.
\item We introduce TCI to model coarse and detail changes through complementary mechanisms. GCCA aggregates coarse changes using spatial context, while SDRA uses sign pairings between detail changes to guide current-detail aggregation, providing change-aware source representations for fusion.
\item We introduce SSR to jointly constrain temporal velocity and acceleration within a source-supported response set. It allows distinct source-supported transitions while penalizing fused temporal responses outside the admissible set.
\item Extensive experiments on four public datasets, temporal consistency analysis, and downstream tracking demonstrate SOTA performance in video fusion and competitive tracking performance.
\end{itemize}

\begin{figure*}[t]
\centering
\includegraphics[width=\textwidth]{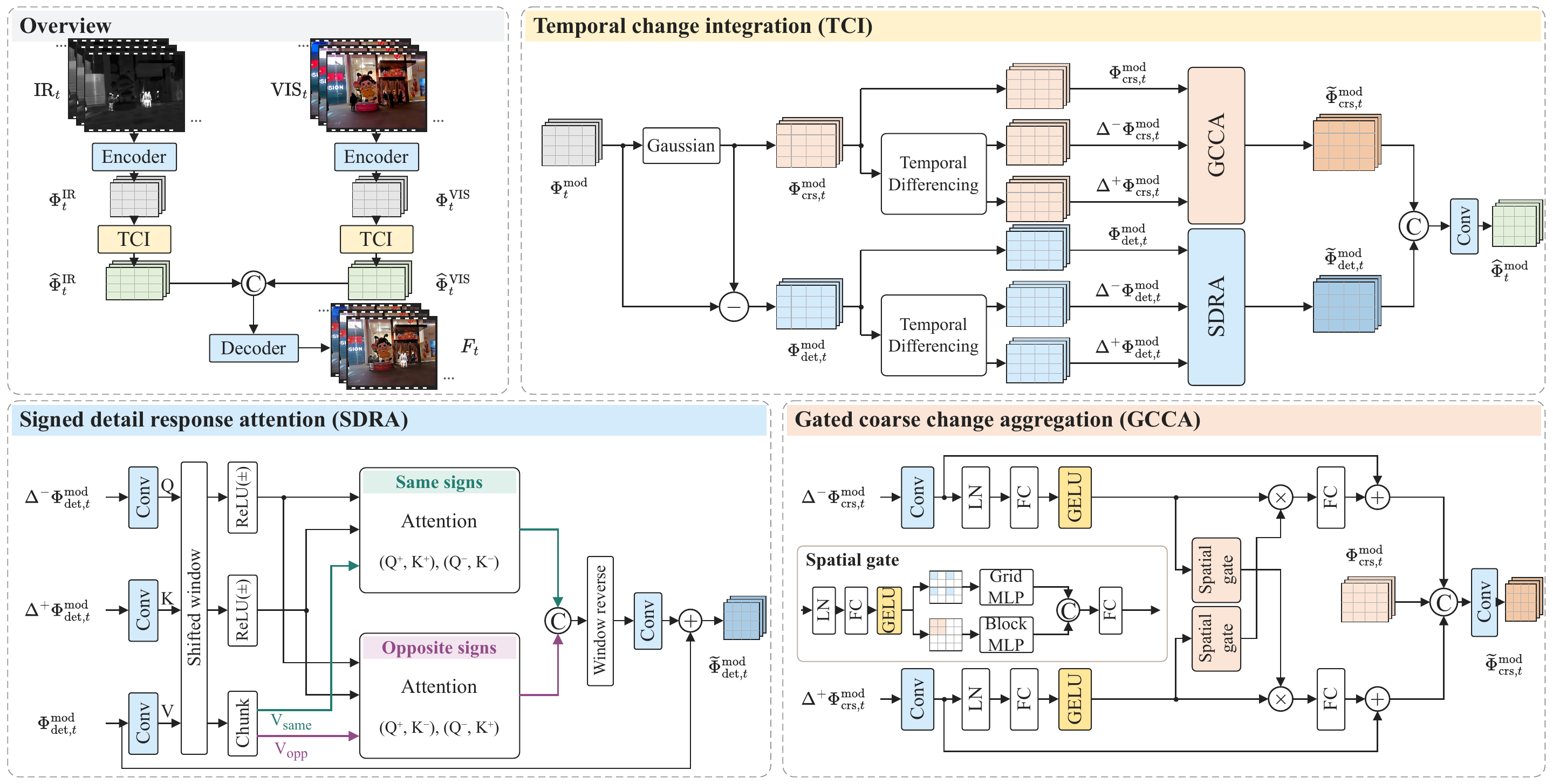}
\caption{Overview of \method. GCCA aggregates coarse changes, while SDRA uses signed change affinities to refine current detail.}
\label{fig:method}
\end{figure*}

\section{Related Work}
\label{sec:related}

\subsection{Infrared--Visible Image Fusion}
IVIF methods combine thermal saliency and visible detail through learned representations and fusion objectives. Feature aggregation and adaptive source-preservation constraints combine complementary content~\cite{li2018densefuse,xu2020u2fusion}, while correlation-based decomposition separates shared and modality-specific information~\cite{zhao2023cddfuse}. Generative methods introduce adversarial or diffusion priors to guide fused-image synthesis~\cite{ma2019fusiongan,zhao2023ddfm}. The desired content is further specified through detection and segmentation supervision~\cite{liu2022target,liu2023multi}, or textual guidance~\cite{yi2024text,cheng2025textfusion,liu2026ptfuse}. These approaches address the content and appearance of individual fused images, whereas IVVF must also preserve how complementary information changes over time.

\subsection{Infrared--Visible Video Fusion}
IVVF methods establish cross-frame dependencies through registration and optical-flow alignment~\cite{xie2024rcvs,qiu2026aerialfusion,zhao2026unified,ding2026cmvf} or temporal feature aggregation~\cite{gong2025temcoco,tang2026videofusion}. Recent approaches organize temporal computation through streaming diffusion and historical guidance~\cite{liu2026streaming,li2026drfusion}, while illumination and uncertainty modeling adapt fusion to changing source quality~\cite{han2026seq,zhao2026uncertainty}. For temporal supervision, matching fused differences to each source separately can impose competing targets when source responses diverge~\cite{gong2025temcoco,tang2026videofusion}.

\section{Method}
\label{sec:method}

\subsection{Motivation}
\label{sec:motivation}
The temporal behavior of a fused region depends on both the content it retains and how that content changes in the source videos. Under divergent source changes, current appearance alone leaves the appropriate fused change ambiguous. Continuing an earlier fused state may retain outdated content, and favoring similarity between adjacent outputs can weaken informative transitions. We therefore relate current content to its preceding and following changes within each modality. The fusion prediction can then use both sources' distinct change contexts to interpret their complementary content (Fig.~\ref{fig:motivation}).

Modeling coarse and detail changes separately helps fusion follow overall appearance variations and preserve structural changes. Coarse-scale appearance variations, such as illumination and thermal-intensity changes, may extend across spatially separated regions. Fine-scale structural variations are more prominent around contours and textures. We therefore separate temporal changes into coarse and detail components. GCCA exchanges spatial context between preceding and following coarse changes, and SDRA uses signed relationships between adjacent detail changes to aggregate current structures. Alongside this change modeling, the fused output requires temporal regulation that accommodates source-supported changes and limits additional fluctuations. SSR addresses this requirement using both sources as a joint reference, alongside spatial supervision for content preservation.

\subsection{Overview}
\label{sec:overview}
Fig.~\ref{fig:method} illustrates the framework of \method. The encoders transform the infrared and visible frames into features $\Phi_t^{\mathrm{mod}}$. Within each modality, TCI relates current content to its preceding and following changes. GCCA aggregates coarse changes using spatial context, while SDRA uses signed relations between adjacent detail changes to refine current structure. The two branch outputs are combined into change-aware features $\widehat\Phi_t^{\mathrm{mod}}$, which are concatenated across modalities and decoded into the fused frame $F_t$. The fusion process is formulated as
\begin{equation}
\begin{gathered}
\Phi_t^{\mathrm{mod}}=\mathit{EN}_{\mathrm{mod}}(\mathrm{mod}_t),\\
\widehat\Phi_t^{\mathrm{mod}}=\operatorname{TCI}(\Phi_{t-1}^{\mathrm{mod}},\Phi_t^{\mathrm{mod}},\Phi_{t+1}^{\mathrm{mod}}),\\
F_t=\mathit{DE}([\widehat\Phi_t^{\mathrm{IR}},\widehat\Phi_t^{\mathrm{VIS}}]),
\end{gathered}
\label{eq:forward}
\end{equation}
where $\mathrm{mod}\in\{\mathrm{IR},\mathrm{VIS}\}$ denotes the modality, $\mathit{EN}_{\mathrm{mod}}$ and $\mathit{DE}$ are the encoders and decoder, and $[\cdot]$ denotes channel concatenation. During training, spatial losses guide content preservation, and SSR uses both sources to jointly regulate fused velocity $v_t^F$ and acceleration $a_t^F$.

\subsection{Temporal Change Integration}
\label{sec:response}
\noindent\textbf{Coarse--detail change representation.}
Coarse-scale appearance variations and fine-scale structural variations benefit from different spatial context. TCI separates coarse and detail features before temporal differencing, allowing each branch to model the corresponding changes,
\begin{equation}
\begin{gathered}
\Phi_{\mathrm{crs},t}^{\mathrm{mod}}
=\mathcal G(\Phi_t^{\mathrm{mod}}),\\
\Phi_{\mathrm{det},t}^{\mathrm{mod}}
=\Phi_t^{\mathrm{mod}}-\Phi_{\mathrm{crs},t}^{\mathrm{mod}},
\end{gathered}
\label{eq:decomposition}
\end{equation}
where $\mathcal G$ is a spatial Gaussian filter. The smoothed component emphasizes coarse appearance, while the residual emphasizes fine structures such as contours and texture.

Comparing each component with both neighboring frames distinguishes continued change from a reversal around the current frame. For the coarse component,
\begin{equation}
\begin{gathered}
\Delta^-\Phi_{\mathrm{crs},t}^{\mathrm{mod}}
=\Phi_{\mathrm{crs},t}^{\mathrm{mod}}-\Phi_{\mathrm{crs},t-1}^{\mathrm{mod}},\\
\Delta^+\Phi_{\mathrm{crs},t}^{\mathrm{mod}}
=\Phi_{\mathrm{crs},t+1}^{\mathrm{mod}}-\Phi_{\mathrm{crs},t}^{\mathrm{mod}}.
\end{gathered}
\label{eq:differences}
\end{equation}
The same differences are computed for detail. Their signs retain increases and decreases in feature responses, and the current component provides the content reference for both intervals. Computing these changes within each modality keeps divergent infrared and visible transitions distinct during encoding.

\noindent\textbf{Gated coarse change aggregation.}
Since coarse-scale appearance variations may extend across spatially distant regions, GCCA aggregates contextual information beyond local neighborhoods. Inspired by the multi-axis cross-gating of MAXIM~\cite{tu2022maxim}, we construct GCCA to exchange spatial context between the preceding and following coarse changes. Block-wise MLPs aggregate context within regions, and grid-wise MLPs connect spatially separated regions. The branch takes current coarse content and its preceding and following changes,
\begin{equation}
\widetilde\Phi_{\mathrm{crs},t}^{\mathrm{mod}}=
\operatorname{GCCA}\!\left(
\Phi_{\mathrm{crs},t}^{\mathrm{mod}},
\Delta^-\Phi_{\mathrm{crs},t}^{\mathrm{mod}},
\Delta^+\Phi_{\mathrm{crs},t}^{\mathrm{mod}}\right).
\label{eq:coarse-gating}
\end{equation}
As illustrated in Fig.~\ref{fig:method}, spatial gates derived from each interval modulate the other interval's changes, allowing both to be interpreted with neighboring temporal context. Each path retains its own residual. Their outputs are then concatenated with current coarse content and projected to obtain $\widetilde\Phi_{\mathrm{crs},t}^{\mathrm{mod}}$, linking the aggregated changes to the appearance being reconstructed.

\noindent\textbf{Signed detail response attention.}
Fine-scale structural variations produce different signed responses in consecutive detail differences, providing cues about whether a variation continues or reverses. Inspired by the polarity-aware interactions of PolaFormer~\cite{meng2025polaformer}, we construct SDRA to model these signed relationships and use them to aggregate current detail. The preceding and following detail differences $\Delta^-\Phi_{\mathrm{det},t}^{\mathrm{mod}}$ and $\Delta^+\Phi_{\mathrm{det},t}^{\mathrm{mod}}$ are projected into query $Q$ and key $K$ representations through a shared bias-free convolution. We separate $Q$ into $Q^+=\ReLU(Q)$ and $Q^-=\ReLU(-Q)$, with analogous parts $K^+$ and $K^-$. Pairs with matching signs form same-sign affinities, while pairs with differing signs form opposite-sign affinities. A separate projection generates $V$ from the current detail $\Phi_{\mathrm{det},t}^{\mathrm{mod}}$, which is split along channels into $V_{\mathrm{same}}$ and $V_{\mathrm{opp}}$. Temporal changes thus determine the aggregation weights, while current detail supplies the content being aggregated.

Within each spatial window, the same-sign and opposite-sign attention outputs are computed as
\begin{equation}
\begin{gathered}
\mathcal A_{\mathrm{same}}=\operatorname{Softmax}\!\left(
\frac{Q^+K^{+\top}+Q^-K^{-\top}}{\sqrt{d_{\mathrm{head}}}}\right)V_{\mathrm{same}},\\
\mathcal A_{\mathrm{opp}}=\operatorname{Softmax}\!\left(
\frac{Q^+K^{-\top}+Q^-K^{+\top}}{\sqrt{d_{\mathrm{head}}}}\right)V_{\mathrm{opp}},
\end{gathered}
\label{eq:polarity-attention}
\end{equation}
where $d_{\mathrm{head}}$ is the per-head dimension of $Q$ and $K$. After merging heads and restoring the spatial layout, the two outputs are concatenated and projected by a $1\times1$ convolution, then added to the current detail through a residual connection. SDRA uses two attention layers with the shifted-window scheme of Swin Transformer~\cite{liu2021swin}; the second layer refines the updated detail using the same temporal differences. The branch output is
\begin{equation}
\widetilde\Phi_{\mathrm{det},t}^{\mathrm{mod}}=
\operatorname{SDRA}\!\left(
\Phi_{\mathrm{det},t}^{\mathrm{mod}},
\Delta^-\Phi_{\mathrm{det},t}^{\mathrm{mod}},
\Delta^+\Phi_{\mathrm{det},t}^{\mathrm{mod}}\right).
\label{eq:detail-update}
\end{equation}

The coarse and detail responses are combined within each modality,
\begin{equation}
\widehat\Phi_t^{\mathrm{mod}}
=\mathcal P_{\mathrm{enc}}([
\widetilde\Phi_{\mathrm{crs},t}^{\mathrm{mod}},
\widetilde\Phi_{\mathrm{det},t}^{\mathrm{mod}}]),
\label{eq:update}
\end{equation}
where $\mathcal P_{\mathrm{enc}}$ is a $1\times1$ convolution. The resulting $\widehat\Phi_t^{\mathrm{mod}}$ combines current appearance with coarse and detail changes for fused-frame reconstruction.

\subsection{Source-supported Regulation}
\label{sec:crp}
Spatial supervision guides the fused frames to preserve complementary content from both modalities, while temporal supervision regulates how this content evolves across frames. Since infrared and visible sources may exhibit different temporal responses to scene changes, independently matching the fused response to each source can introduce conflicting constraints. To address this, we introduce source-supported regulation (SSR), which jointly characterizes temporal changes from both sources in the velocity--acceleration space.
\begin{equation}
\begin{gathered}
v_t^{\mathrm{mod}}=\mathrm{mod}_{t+1}-\mathrm{mod}_{t-1},\\
a_t^{\mathrm{mod}}=\mathrm{mod}_{t+1}-2\mathrm{mod}_t+\mathrm{mod}_{t-1},\\
\mathbf R_t^{\mathrm{mod}}=(v_t^{\mathrm{mod}},a_t^{\mathrm{mod}})^\top.
\end{gathered}
\label{eq:temporal-response}
\end{equation}
The same operators give the fused response $\mathbf R_t^F$. Velocity captures net change across the three frames, while acceleration measures the difference between consecutive increments~\cite{jayaraman2016slow,zhang2017video}. Their joint representation distinguishes a steady trend from a fluctuating response with the same net change.

\begin{figure}[t]
\centering
\includegraphics[width=\columnwidth]{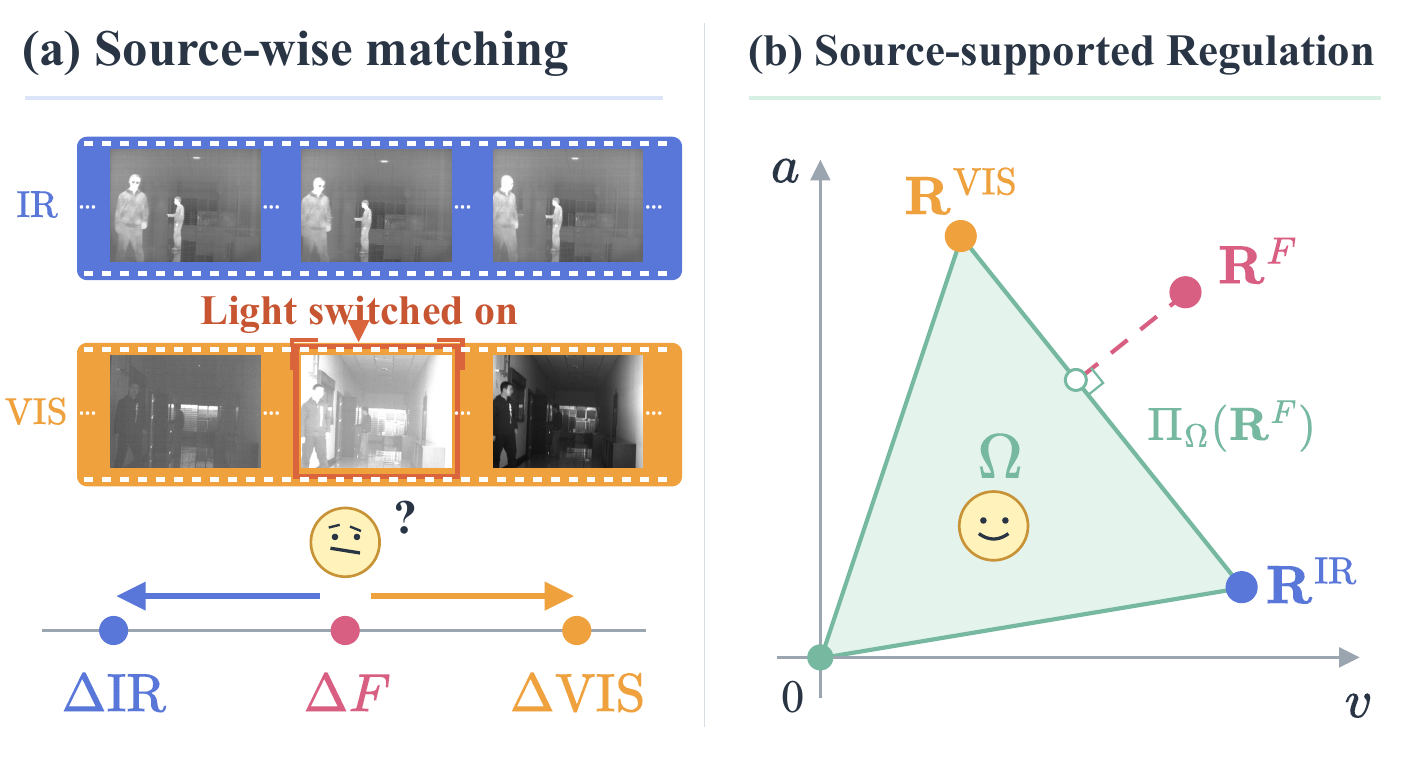}
\caption{From separate targets to a shared response set. SSR allows any response inside the filled source-supported set. Outside it, the distance to the nearest point defines the temporal penalty.}
\label{fig:sctc-motivation}
\end{figure}

The two sources define a filled admissible set at each pixel,
\begin{equation}
\Omega_t=\{\alpha\mathbf R_t^{\mathrm{IR}}+\beta\mathbf R_t^{\mathrm{VIS}}
\mid\alpha,\beta\geq0,\ \alpha+\beta\leq1\}.
\label{eq:response-set}
\end{equation}
The shared coefficients $\alpha$ and $\beta$ couple both coordinates to the same source mixture. The set includes either source response, their mixtures, and attenuated responses (Fig.~\ref{fig:sctc-motivation}), allowing a transition present in one modality alone.

SSR minimizes the Euclidean distance to this set,
\begin{equation}
\lossSSR=\left\langle\min_{\mathbf u\in\Omega_t}
\|\mathbf R_t^F-\mathbf u\|_2\right\rangle_{t,p}.
\label{eq:crp}
\end{equation}
Here, $\langle\cdot\rangle_{t,p}$ denotes averaging over valid response times and pixels in the batch. When both sources remain unchanged, spatial supervision preserves fused content and SSR suppresses additional output fluctuations.

\subsection{Loss Function}
\label{sec:loss}
The training objective combines spatial fusion quality with temporal response compatibility,
\begin{equation}
\begin{gathered}
\mathcal L=\mathcal L_{\mathrm{spatial}}+\lambda\lossSSR,\quad\lambda=10,\\
\mathcal L_{\mathrm{spatial}}
=\mathcal L_{\mathrm{int}}+5\mathcal L_{\mathrm{grad}}
+\mathcal L_{\mathrm{color}}+0.5\mathcal L_{\mathrm{ssim}}.
\end{gathered}
\label{eq:total}
\end{equation}
Following UniVF~\cite{zhao2026unified}, the intensity and gradient terms use the maximum source luminance and Sobel magnitude~\cite{gonzalez2018digital} as their respective L1 targets. The color term matches visible chroma, and the structure term averages the SSIM losses~\cite{wang2004image} against both sources. Together, spatial supervision and SSR help preserve source-supported changes while suppressing unsupported temporal fluctuations.

\input{tables/main_comparison}

\begin{figure*}[t]
\centering
\includegraphics[width=\textwidth]{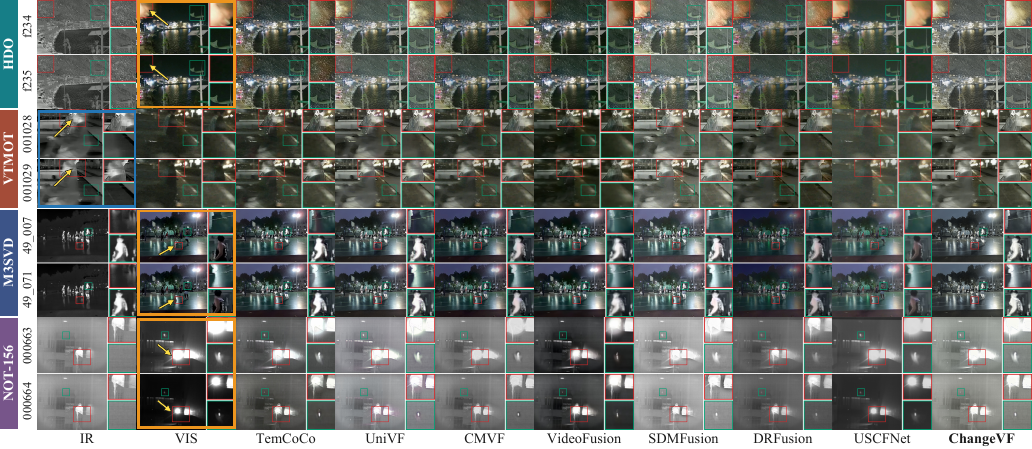}
\caption{Qualitative comparisons under divergent source changes. Orange and blue borders highlight visible and infrared changes, respectively. Red and green boxes indicate enlarged regions.}
\label{fig:qualitative}
\end{figure*}

\section{Experiments}
\label{sec:experiments}

\subsection{Experimental Setup}
\noindent\textbf{Datasets.}
We conduct experiments on VTMOT~\cite{zhu2025visible}, M3SVD~\cite{tang2026videofusion}, NOT-156~\cite{sun2025not}, and HDO~\cite{xie2024rcvs}. The model is trained on the official VTMOT training split and evaluated on the official test splits of VTMOT, M3SVD, and NOT-156. For HDO, which has no official split, we use the entire dataset for evaluation.

\noindent\textbf{Implementation details.}
The encoders and decoder use Restormer blocks~\cite{zamir2022restormer} with 32 feature channels. During training, the model takes five consecutive frame pairs and predicts three interior frames. Gaussian decomposition uses a $5\times5$ kernel with $\sigma=1$. SDRA uses two successive $16\times16$ window-attention layers with shifts of 0 and 8 pixels and four heads. We train the model for 20,000 iterations on a single NVIDIA RTX 3090 GPU, using Adam with an initial learning rate of $10^{-4}$, an effective batch size of 32, and $128\times128$ random crops. At inference, three consecutive frame pairs are used to predict the center frame.

\noindent\textbf{Compared methods.}
We compare \method with seven recent state-of-the-art video fusion methods, including TemCoCo~\cite{gong2025temcoco}, UniVF~\cite{zhao2026unified}, CMVF~\cite{ding2026cmvf}, VideoFusion~\cite{tang2026videofusion}, SDMFusion~\cite{liu2026streaming}, DRFusion~\cite{li2026drfusion}, and USCFNet~\cite{zhao2026uncertainty}.

\noindent\textbf{Evaluation metrics.}
We evaluate temporal consistency using MS2R~\cite{zhao2026unified} and feaCD~\cite{gong2025temcoco}, and single-frame fusion quality using MI~\cite{qu2002information}, MS-SSIM~\cite{wang2003multiscale}, SCD~\cite{aslantas2015new}, and VIF~\cite{sheikh2006image}. Lower values are better for the temporal metrics, and higher values are better for the single-frame metrics.

\begin{figure*}[t]
\centering
\includegraphics[width=\textwidth]{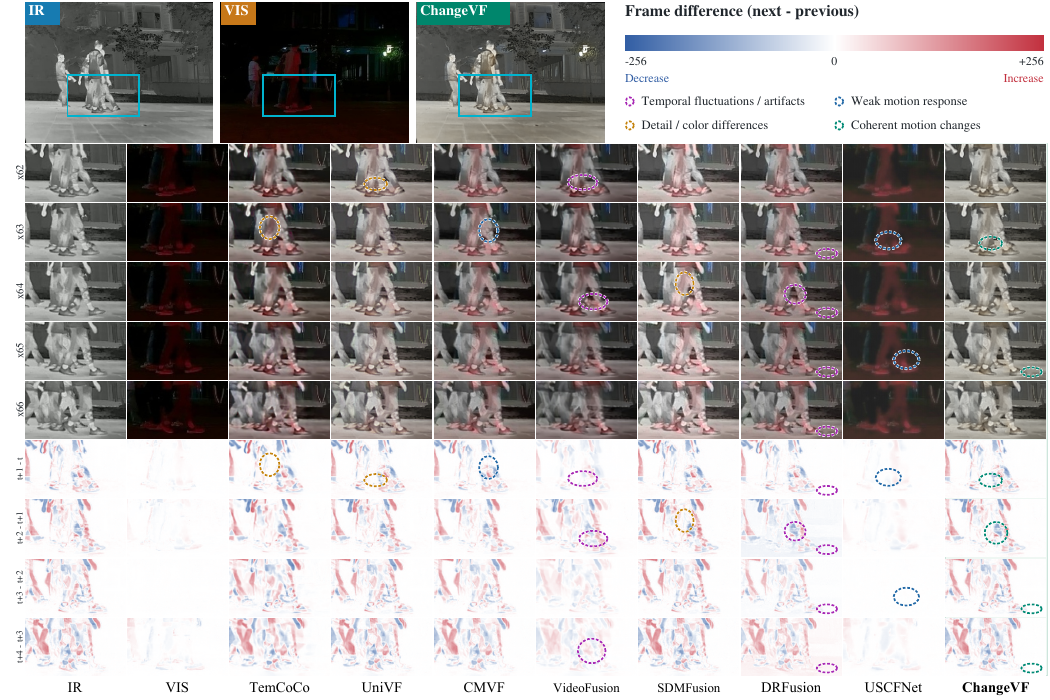}
\caption{Temporal consistency of leg motion on HDO. Consecutive crops and their signed differences.}
\label{fig:temporal}
\end{figure*}

\subsection{Main Comparison}
\begingroup
\microtypesetup{expansion=false}
Tab.~\ref{tab:standard} and Fig.~\ref{fig:qualitative} show that \method achieves leading temporal consistency and competitive single-frame fusion quality across all four datasets.
\par\endgroup

Specifically, Tab.~\ref{tab:standard} shows that \method ranks among the top two on both temporal metrics, MS2R and feaCD, across all four datasets. It also achieves the highest SCD on all four datasets, indicating strong preservation of complementary source information. Fig.~\ref{fig:qualitative} illustrates how the methods handle changes in different modalities. In HDO, the visible illumination abruptly disappears while the infrared scene remains largely stable. TemCoCo, which uses temporal consistency constraints, retains a trace of the earlier bright region, whereas \method faithfully follows the visible change while preserving the infrared structure. In VTMOT, the rapid movement of a person on an electric bike produces a pronounced infrared change, and some methods lose the foreground information. The rider is barely visible in VideoFusion's second frame, while \method preserves the target response together with the detail and intensity of the background lights.

These results suggest that emphasizing temporal consistency alone can retain outdated content or weaken genuine source changes. By modeling source changes and regulating the fused response with both inputs, \method preserves complementary information as the scene changes.

\Needspace{4\baselineskip}
\subsection{Temporal Consistency Analysis}
\label{sec:temporal}
Fig.~\ref{fig:temporal} compares five consecutive lower-limb crops and their signed differences. Infrared reveals moving-leg structures that are weak in the visible input. VideoFusion blurs or repeats foot contours, and DRFusion introduces intensity fluctuations in the legs and background. \method retains distinct leg and foot structures throughout the sequence.

The difference maps further reveal how these structures change over time. VideoFusion produces diffuse responses around blurred or repeated contours, and DRFusion introduces additional changes in the background. \method retains localized changes along moving leg boundaries while keeping background responses weak. We believe that this behavior benefits from TCI's explicit modeling of temporal changes. GCCA aggregates spatial context from coarse changes to interpret broader background variations, while SDRA uses signed relationships between adjacent detail changes to preserve moving leg contours. SSR further constrains fused velocity and acceleration using both sources, accommodating infrared-supported motion while limiting additional background fluctuations.

\begin{figure*}[t]
\centering
\includegraphics[width=\textwidth]{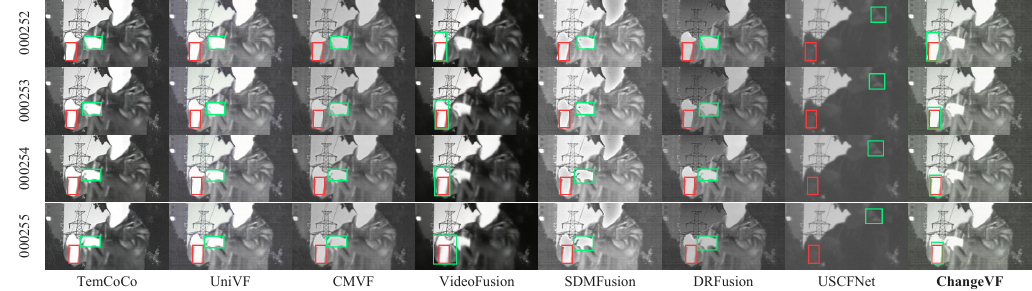}
\caption{Qualitative tracking comparison on NOT-156. Red and green boxes denote ground-truth and predicted locations, respectively.}
\label{fig:tracking}
\end{figure*}

\subsection{Object Tracking}
\label{sec:tracking}
We use object tracking to evaluate whether video fusion preserves complementary target cues and their temporal coherence for reliable localization across frames. We evaluate the eight fusion methods on the official NOT-156 test set~\cite{sun2025not} using the pretrained ARTrackV2-B-256 tracker~\cite{bai2024artrackv2}. We report percentage scores (higher is better) for AUC~\cite{fan2019lasot}, DP@20~\cite{wu2013online}, normalized precision (NP@0.2)~\cite{bai2024artrackv2}, and success rates (SR@0.5 and SR@0.75)~\cite{huang2019got}. 

\input{tables/tracking_comparison}

\input{tables/ablation}

\begin{figure}[t]
\centering
\includegraphics[width=\columnwidth]{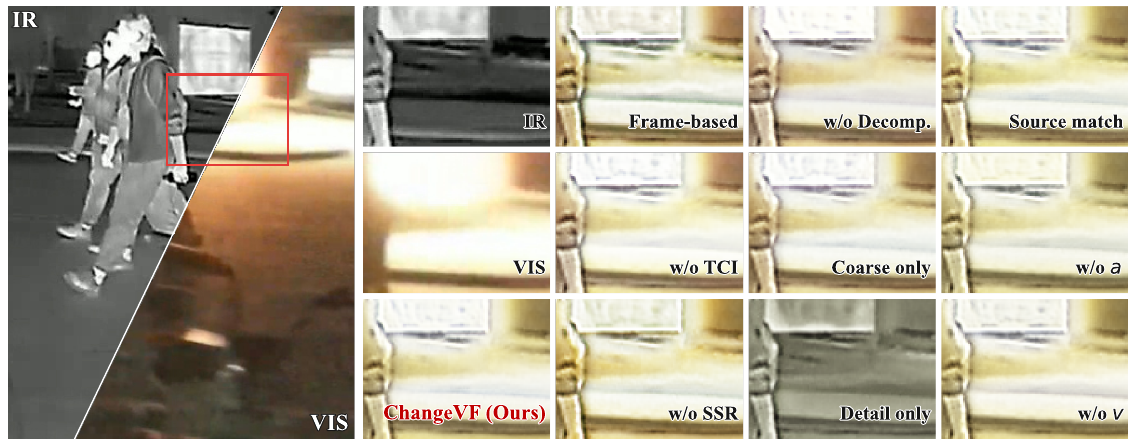}
\caption{Visualization of ablation results on VTMOT.}
\label{fig:ablation}
\end{figure}

As shown in Tab.~\ref{tab:tracking}, \method ranks first among the compared fusion methods on all five tracking metrics, achieving 55.17 on SR@0.75. In Fig.~\ref{fig:tracking}, the bottle is difficult to distinguish in the USCFNet results, and the tracker drifts to the background. TemCoCo, UniVF, and DRFusion track a nearby distractor, while VideoFusion gradually deviates from the target. Loss of target cues and inconsistent appearance across frames can make such localization errors more likely. In contrast, \method preserves the target and maintains a closer match to its ground-truth location.

We believe that this tracking performance benefits from the balance between single-frame quality and temporal consistency. On NOT-156, \method achieves the best SCD and ranks among the top two on MS2R and feaCD, preserving complementary target information while maintaining coherent changes across frames. This balance helps the tracker localize the target as the two sources change differently, extending the benefits of our fusion design to downstream tracking.

\Needspace{5\baselineskip}
\subsection{Ablation Study}
\label{sec:ablation}
We conduct ablation studies on VTMOT to evaluate the effectiveness of our model (Tab.~\ref{tab:ablation} and Fig.~\ref{fig:ablation}). In particular, Var.~IV feeds both branches the same undecomposed features and their temporal differences. Var.~VII replaces SSR with the summed L1 distances between fused adjacent-frame differences and those of each source. Additional ablation studies are provided in the supplementary material.

\begin{figure}[t]
\centering
\includegraphics[width=\columnwidth]{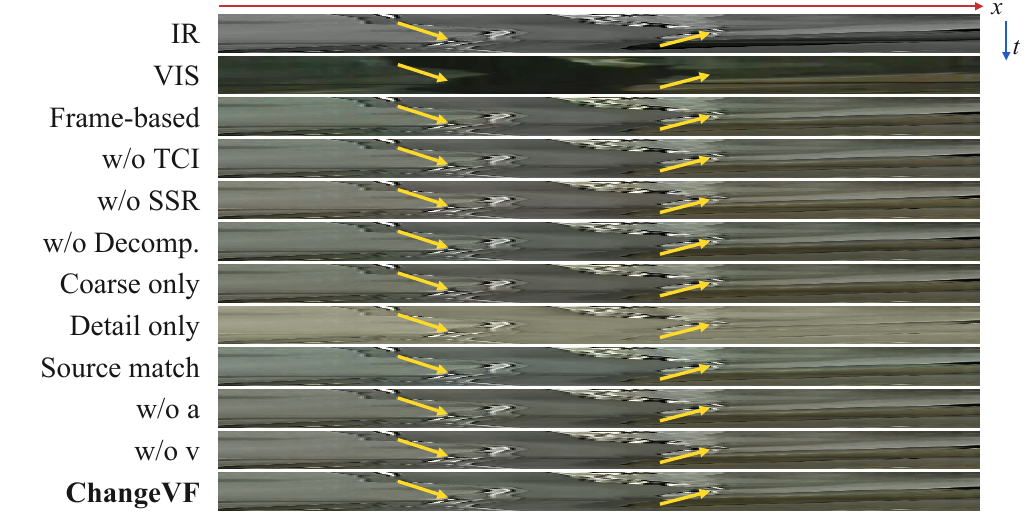}
\caption{Temporal ablation on VTMOT (50 frames).}
\label{fig:ablation-temporal}
\vspace{-8pt}
\end{figure}

Vars.~II and III worsen both temporal metrics in Tab.~\ref{tab:ablation}, demonstrating the contributions of TCI and SSR to coherent fusion. Var.~IV also increases temporal errors, highlighting the value of separating coarse and detail changes. Var.~VII is weaker on both temporal metrics, showing the benefit of accommodating divergent source changes through an admissible set. Figs.~\ref{fig:ablation} and~\ref{fig:ablation-temporal} show that the complete model retains infrared contours and visible appearance with a coherent temporal trace.

Var.~VI retains an infrared edge but reduces SCD, highlighting the role of coarse context. Vars.~VIII and IX improve SCD but worsen both temporal metrics, suggesting a trade-off between source-detail preservation and temporal consistency.

\vspace{-4pt}
\Needspace{12\baselineskip}
\section{Conclusion}
Infrared and visible videos can change differently, complicating the preservation of informative transitions and temporal continuity. We propose \method to model these changes. TCI integrates coarse and signed detail changes with current content, while SSR regulates fused velocity and acceleration using both sources. Experiments on four datasets show a favorable balance between single-frame quality and temporal consistency, with benefits for downstream tracking. These findings suggest that temporal stabilization should accommodate source changes while limiting additional blur, artifacts, and fluctuations.

\section*{Acknowledgments}
This work was supported by the National Natural Science Foundation of China under Grant 62471329.

\section*{LLM Usage Statement}
ChatGPT (OpenAI) was used to assist with manuscript drafting and editing, and figure layout and labeling. The authors made all final scientific decisions, designed and conducted all experiments, analyzed and verified all reported results, and take full responsibility for the final content of the manuscript.

\FloatBarrier
{\small\bibliographystyle{ieeenat_fullname}\bibliography{reference}}
\end{document}


\setcounter{page}{11}
\twocolumn[
  \centering\Large
  \textbf{ChangeVF: Modeling Divergent Source Changes\\for Infrared--Visible Video Fusion}\par
  \vspace{0.5em}
  Supplementary Material\par
  \vspace{1em}
]
\raggedbottom
\setlength{\textfloatsep}{12pt plus 2pt minus 2pt}
\setlength{\dbltextfloatsep}{12pt plus 2pt minus 2pt}
\setlength{\floatsep}{10pt plus 2pt minus 2pt}
\setlength{\dblfloatsep}{10pt plus 2pt minus 2pt}
\renewcommand{\dbltopfraction}{0.95}
\renewcommand{\topfraction}{0.95}
\setcounter{dbltopnumber}{3}
\makeatletter
\setlength{\@fptop}{0pt}
\setlength{\@dblfptop}{0pt}
\makeatother
\appendix
\renewcommand{\thetable}{S\arabic{table}}
\renewcommand{\thefigure}{S\arabic{figure}}

\section{Implementation Details}
\noindent\textbf{Training and inference.}
Experiments are run on Ubuntu 20.04. Training uses the VTMOT training split~\cite{zhao2026unified} for 20,000 iterations with Adam, an initial learning rate of $10^{-4}$, and $128\times128$ crops. A mini-batch of four clips is accumulated over eight steps, giving an effective batch size of 32. Five consecutive frame pairs produce three interior predictions during training. Inference uses a sliding three-frame window to predict its center frame.

\noindent\textbf{Model configuration.}
The feature width is 32. Gaussian decomposition uses a $5\times5$ kernel with $\sigma=1$. GCCA uses $8\times8$ blocks and a $4\times4$ grid. SDRA uses four heads and two $16\times16$ window-attention layers with shifts of 0 and 8 pixels. Its query and key projections share a bias-free convolution. The temporal loss weight is $\lambda=10$.

\noindent\textbf{Training seeds.}
We use seed 2027 for the main comparisons, ablations, and component-design experiments. Tab.~\ref{tab:seeds} reports all six metrics on VTMOT across seven training seeds, with their means and sample variances. The standard deviation is below 1.3\% of the mean for each metric, indicating stable performance across the tested seeds.
\input{supp/tables/multi_seed_results}

\begin{figure}[!t]
\centering
\includegraphics[width=\columnwidth]{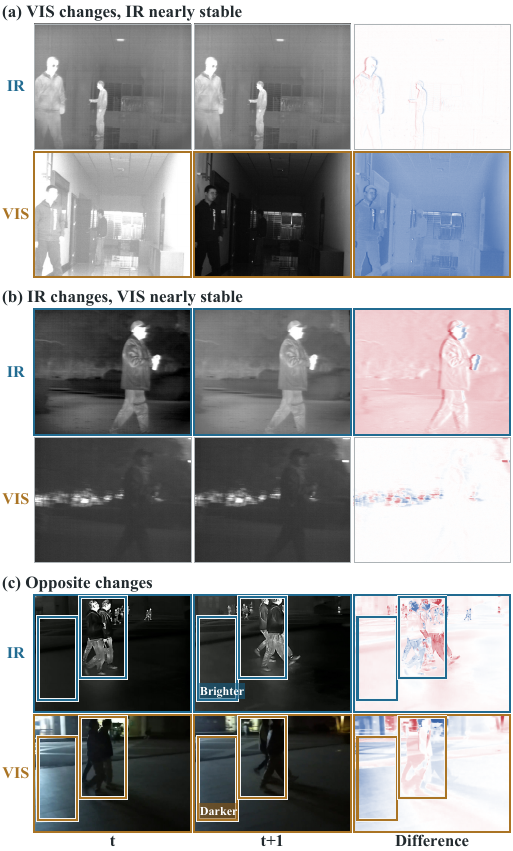}
\caption{Three pairs of representative divergent source changes and their signed differences: (a) visible-only change, (b) infrared-only change, and (c) opposite changes in the same region.}
\label{fig:source}
\end{figure}

\section{Model Complexity}
We measure parameter counts and FLOPs using real $640\times480$ frames from the VTMOT test set to evaluate model efficiency.
\input{supp/tables/model_complexity}

Tab.~\ref{tab:complexity} shows that \method uses 0.208M parameters, approximately 2.3\% of UniVF and 1.1\% of TemCoCo. Its 331.383 GFLOPs per fused frame are lower than UniVF, TemCoCo, VideoFusion, SDMFusion, and DRFusion.

\section{Divergent Source Changes}
Infrared and visible sensors respond to different physical quantities, so the two modalities record the scene through different physical processes. Infrared intensity follows emitted thermal radiation and depends mainly on surface temperature and emissivity, whereas visible intensity follows reflected light and depends mainly on illumination and reflectance. A scene change affecting one process therefore need not produce a corresponding change in the other modality. Illumination changes, such as a light being switched on or a target entering shadow, alter visible intensity within one frame interval while thermal emission remains nearly unchanged. Temperature changes, such as a target warming up or its thermal structure changing with pose, alter infrared intensity with little corresponding visible change, particularly when the visible contrast is low at night. When a region becomes warmer while receiving less illumination, or cooler while receiving more, the two modalities change in opposite directions within the same region. Divergent source changes are therefore common whenever these physical conditions occur, rather than an occasional artifact of a particular sequence.

Fig.~\ref{fig:source} shows three pairs of source frames and their signed differences, one pair for each of the three cases summarized in the overview figure of the main paper: a visible-only change, an infrared-only change, and opposite changes in the same region. The pairs are representative rather than exhaustive, covering unequal change magnitudes in either modality and opposite change directions within one region. The time-varying illumination studied by Seq-IF~\cite{han2026seq} falls under the illumination case. Because divergence follows from the imaging physics rather than from a particular dataset, \method models temporal changes in both modalities through TCI and uses SSR to regulate fused responses under all three forms.

\section{Additional Temporal Analysis}
\begin{figure*}[t]
\centering
\includegraphics[width=\textwidth]{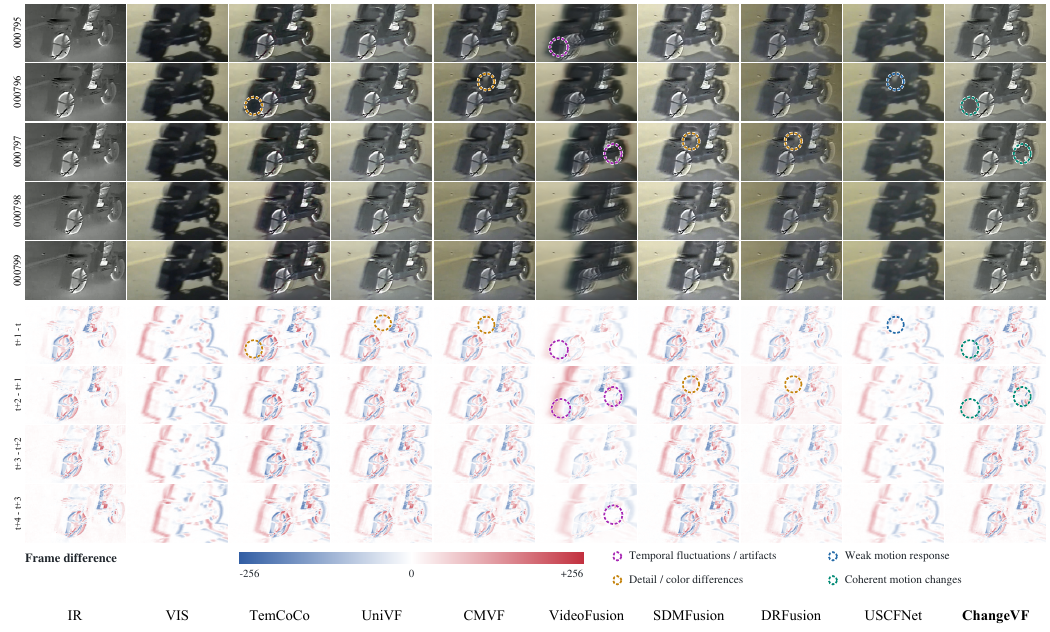}
\caption{Temporal comparison of an electric-bike rider on VTMOT.}
\label{fig:temporal-pedestrian}
\end{figure*}

Fig.~\ref{fig:temporal-pedestrian} follows an electric-bike rider across consecutive frames. Infrared reveals the rider's lower leg and wheel contours, while these structures are weak in the visible input. VideoFusion blurs the wheel spokes and leaves repeated contours around the moving wheels, producing diffuse responses in the difference maps. USCFNet retains the dark visible appearance but loses much of the infrared wheel and leg detail. \method preserves the wheel rims, spokes, and foot boundaries throughout the sequence. Its localized positive and negative responses follow the moving contours, retaining their structure as the rider changes position.

\begin{figure*}[t]
\centering
\includegraphics[width=\textwidth]{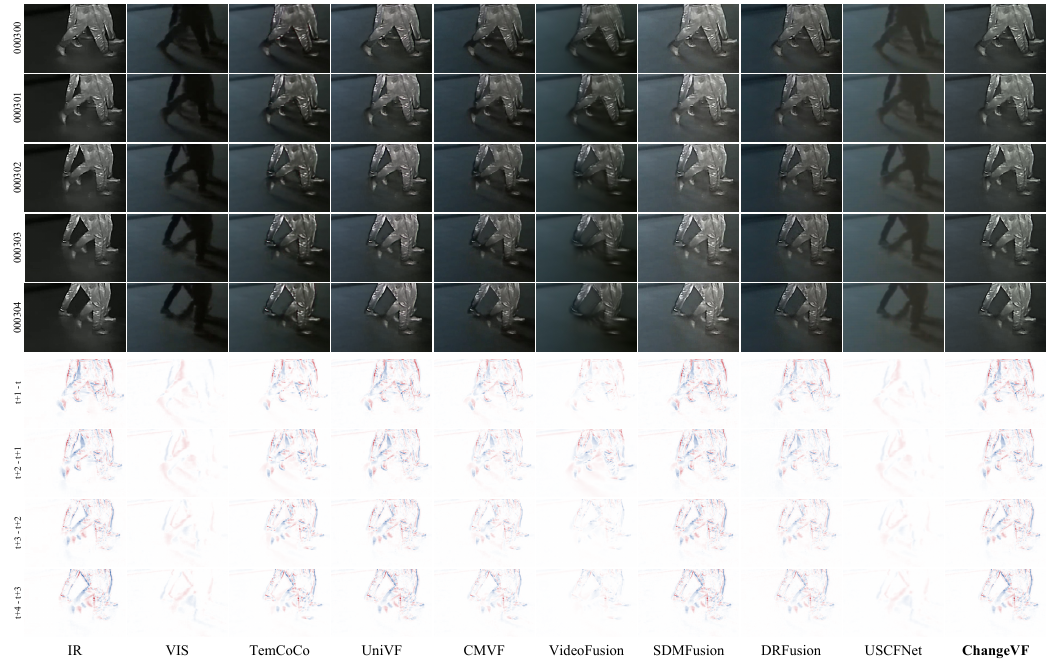}
\caption{Temporal comparison of walking targets on VTMOT.}
\label{fig:temporal-walking}
\end{figure*}

Fig.~\ref{fig:temporal-walking} further examines walking targets whose legs have different contrast in the two modalities. VideoFusion produces softer foot boundaries and broader changes around the moving shoes, while USCFNet weakens the thermal structures of the rider's trousers and feet. \method retains distinct leg boundaries and foot positions across frames. The corresponding difference maps delineate changes along the leg and shoe contours, revealing the spatial structure of their motion.

When the sources provide unequal motion cues, excessive temporal smoothing can suppress genuine changes together with appearance fluctuations. TCI integrates the preceding and following coarse- and detail-scale changes from each source with the current content, allowing infrared motion cues to remain available when visible target contrast is weak. SSR jointly regulates fused velocity and acceleration through the source-supported set, accommodating these changes while constraining incompatible fluctuations. Together with spatial guidance on content preservation, these designs maintain clear target structures and coherent motion across frames.

\begin{figure*}[t]
\centering
\includegraphics[width=\textwidth]{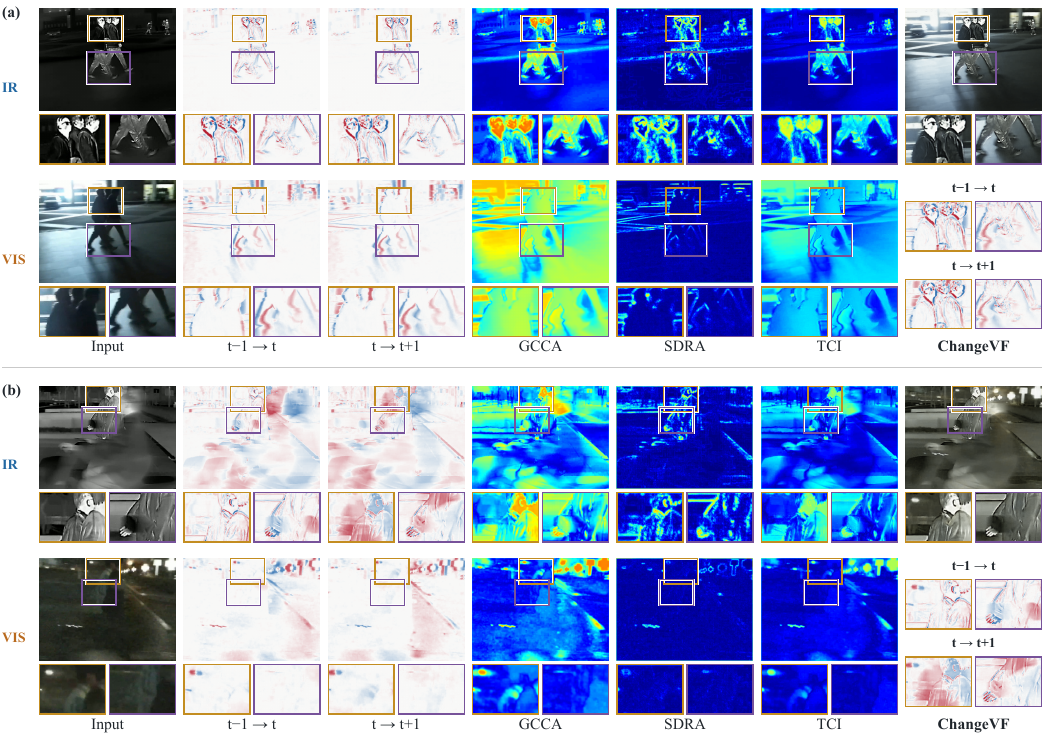}
\caption{Features, temporal changes, and fusion results.}
\label{fig:features}
\end{figure*}

\section{Feature Visualization}
Fig.~\ref{fig:features} compares source changes, branch features, and fusion results in two scenes. In (a), GCCA produces spatially extended responses across the pedestrians and road, and SDRA emphasizes head--shoulder and leg contours. These complementary responses remain visible in TCI, and the fused frame preserves both the foreground structures and the visible appearance.

In (b), rapid foreground motion produces pronounced infrared changes under weak visible target contrast. The enlarged regions show concentrated SDRA responses along the collar, clothing folds, and hand boundaries. These structures are retained in TCI and the fused frame, together with the visible background lights. The signed differences show changes around the same contours across adjacent intervals. These observations suggest that using temporal change context to aggregate current detail helps preserve fine structures under divergent source changes, complementing the broad appearance context provided by GCCA.

\section{Feature Decomposition}
Tab.~\ref{tab:operator} compares Gaussian filtering with average pooling and a fixed frequency-domain low-pass filter to examine how the separation of coarse and detail features affects change modeling. Each operator produces a coarse component, with the residual forming the detail component. The default Gaussian uses a $5\times5$ kernel with $\sigma=1$.
\input{supp/tables/decomposition_operator}

The differences among the three operators are relatively small, and no operator dominates all six metrics. We therefore select the decomposition based on how well its frequency characteristics separate broad appearance variations from contour-level structures, rather than relying on any single metric. The fixed frequency-domain cutoff implements an ideal low-pass filter. Its oscillatory impulse response causes ringing near strong edges, which enters the detail residual and may be interpreted by SDRA as signed structural changes. Moreover, the global Fourier basis assumes periodic boundary conditions, making the decomposition sensitive to padding. A box filter has a slowly decaying frequency response, so coarse and detail are less well separated, and the pooling grid introduces block boundaries unrelated to scene structure. Gaussian filtering has a smooth, monotonic frequency response without ringing, and its weights are isotropic and translation-equivariant. Consequently, the coarse component captures broad appearance variations, while the residual retains edges and texture. Gaussian filtering is therefore better aligned with the assumptions underlying the two branches, while its performance remains close to the best across all six metrics.

We vary the Gaussian kernel size $k$ and standard deviation $\sigma$ separately (Tab.~\ref{tab:gaussian}). The default gives the lowest temporal errors and stays close to the best on the single-frame metrics, and the differences across settings are small. A $3\times3$ kernel with $\sigma=1$ truncates the Gaussian before its tail decays, so more contour-scale structure remains in the coarse component: SCD improves, but the temporal errors rise because changes that belong to the detail branch are aggregated by GCCA. With $\sigma=0.5$ at $k=5$, the coarse component retains too much fine structure, and the metrics worsen. With $\sigma=1.5$ or $k=7$, smoothing extends past the contour scale, so slowly varying shading enters the detail residual and the temporal errors increase. The default therefore separates broad appearance variation from contour-scale structure at the scale of the changes that TCI models.
\input{supp/tables/gaussian_parameters}

\section{Branch Operations}
\subsection{Assignment of Branch Operations}
We assign GCCA and SDRA to the coarse and detail components in four combinations, with each operator receiving current content and its preceding and following changes. This tests whether the two forms of change benefit from different aggregation mechanisms. Among the four branch assignments in Tab.~\ref{tab:assignment}, the default GCCA/SDRA assignment achieves the highest SCD and ranks second in MS2R, MS-SSIM, and VIF. Using SDRA in both branches improves the temporal metrics and VIF, but reduces SCD from 1.6075 to 1.5332. Reversing the assignment raises MI while lowering MS-SSIM, SCD, and VIF. GCCA connects spatially separated regions to interpret broad appearance changes, while SDRA uses signed relations between adjacent detail changes to guide structural aggregation. Their complementary assignment provides the strongest SCD among the four assignments while maintaining competitive temporal consistency, supporting the coarse/detail division in TCI.
\input{supp/tables/branch_assignment}

\subsection{Alternative Branch Operations}
We replace GCCA with two separate MLP paths for the preceding and following coarse changes, followed by concatenation. A simple-gating variant uses a $1\times1$ convolution of the concatenated changes to predict two sigmoid gates. Each gate weights its corresponding change, and the gated changes are concatenated with current coarse features and projected to the branch output. Comparing this local gating with GCCA examines the value of spatial-context exchange for coarse-scale appearance variations. For detail aggregation, we compare SDRA with a version without sign pairing and with ordinary window attention.

In Tab.~\ref{tab:branches}, the two-MLP variant worsens both temporal metrics and lowers VIF. Simple gating slightly improves feaCD, MI, and VIF, whereas GCCA yields lower MS2R and higher MS-SSIM and SCD. This trade-off supports exchanging spatial context across regions when aggregating broad appearance changes. Removing sign pairing worsens both temporal metrics and lowers SCD. Ordinary attention improves MS-SSIM at the cost of higher temporal errors, supporting SDRA's use of distinct same-sign and opposite-sign affinities to aggregate current detail.
\input{supp/tables/branch_operations}

\section{Design of Source-Supported Regulation}
The main paper formulates SSR as the distance from the fused response $\mathbf R_t^F=(v_t^F,a_t^F)$ to a filled set spanned by the two source responses. The penalty therefore depends on the shape of that set and on how the residual is measured, and three design choices determine both: the velocity--acceleration weighting sets the metric on the $(v,a)$ plane, coefficient sharing decides whether one source mixture explains both coordinates, and the lower bound decides whether single-source and attenuated responses are admissible. The default uses 1:1 weighting, shared coefficients, and a zero lower bound; each choice is examined below.

\subsection{Velocity--Acceleration Weighting}
We compare velocity-to-acceleration ratios from 1:5 to 5:1 (Tab.~\ref{tab:weights}). Both coordinates are first- and second-order differences of the same source signal, and the admissible set is the triangle spanned by the two source response vectors and the origin. Rescaling one coordinate makes the distance anisotropic: when velocity is emphasized, responses with little net change but large reversals incur a smaller penalty, potentially allowing temporal oscillations. Conversely, when acceleration is emphasized, responses with large steady displacements may incur a smaller penalty, potentially allowing temporal drift. These are the two failure modes that SSR is meant to suppress, so neither extreme is desirable.

The two temporal metrics change only slightly across these ratios, indicating that SSR is relatively insensitive to the weighting choice. The metrics nevertheless follow the expected direction: emphasizing velocity raises SCD and MS-SSIM at the cost of the temporal errors, while emphasizing acceleration slightly lowers feaCD but raises MS2R and lowers VIF. Equal weighting yields the lowest MS2R and the highest VIF, with feaCD remaining close to its minimum. This balance is consistent with avoiding a preference for either failure mode; we therefore retain the 1:1 ratio.
\input{supp/tables/ssr_weights}

\subsection{Shared Source Coefficients}
In the main paper's formulation, a point of the admissible set is $\alpha\mathbf R_t^{\mathrm{IR}}+\beta\mathbf R_t^{\mathrm{VIS}}$ with one pair $(\alpha,\beta)$ for both coordinates, so each source mixture contributes a single, fixed response vector. We compare this design with independent coefficient pairs $(\alpha_v,\beta_v)$ and $(\alpha_a,\beta_a)$, each nonnegative with sum at most one, projecting velocity and acceleration separately and combining the residuals through a joint Euclidean norm. Untying the coefficients enlarges the admissible set, because the shared variant is the diagonal case $\alpha_v=\alpha_a$ and $\beta_v=\beta_a$. The nearest target in the enlarged set need not use one mixture consistently for both coordinates: the fused net change may be explained by one modality while its progression is explained by the other. This reintroduces the conflicting constraints that SSR is designed to avoid.

The measured differences are small but consistent with this reading: shared coefficients lower both temporal errors and raise MI and VIF, whereas independent coefficients slightly raise MS-SSIM and SCD. We keep the shared coefficients because they couple the amount of change and its interval-to-interval variation to the same source mixture.
\input{supp/tables/ssr_coefficient_sharing}

\subsection{Nonzero Source Coefficients}
The zero lower bound keeps the response of either source, their mixtures, and attenuated responses in the admissible set, as discussed in the main paper. A positive lower bound instead restricts the reachable range around the single-source response endpoints and for weak responses, rather than removing single-modality-supported changes entirely. In particular, the exact endpoints $\alpha=0$ and $\beta=0$ and responses with $\alpha+\beta<2\epsilon$ become inadmissible, so the nearest admissible point to a single-source transition is a compromise between the moving and the static source, and the penalty pulls the fused response toward the static one. Raising $\epsilon$ should therefore reduce the response to divergent changes even though it tightens the constraint.

We compare the default constraints with positive lower bounds,
\begin{equation}
\Omega_t^{\epsilon}=\{\alpha\mathbf R_t^{\mathrm{IR}}+\beta\mathbf R_t^{\mathrm{VIS}}
\mid\alpha,\beta\geq\epsilon,\ \alpha+\beta\leq1\}.
\label{eq:ssr-positive-coefficients}
\end{equation}
Tab.~\ref{tab:ssr-bounds} follows this expectation: as the bound rises, both temporal errors increase, MS-SSIM and SCD improve, and MI decreases. This is consistent with a more conservative constraint that keeps the fused output close to the content shared by both sources and weakens the changes that distinguish them. Since preserving source-supported changes is the purpose of SSR and the single-frame gains are small, we retain the zero lower bound.
\input{supp/tables/ssr_coefficient_bounds}

\FloatBarrier
{\small\bibliographystyle{ieeenat_fullname}\bibliography{reference}}

%% file: tables/main_comparison.tex
\begin{table*}[t]
\centering
\caption{Comparison on four datasets. The top three results are marked in \colorbox{firstcolor}{red}, \colorbox{secondcolor}{blue}, and \colorbox{thirdcolor}{green}, respectively.}
\label{tab:standard}
\fontsize{7}{8.4}\selectfont
\setlength{\tabcolsep}{1pt}
\renewcommand{\arraystretch}{1.08}
\begin{tabular*}{\linewidth}{@{\extracolsep{\fill}}l c *{6}{c} l c *{6}{c}@{}}
\toprule
\multicolumn{8}{c}{\textbf{(a) VTMOT}~\cite{zhu2025visible}} & \multicolumn{8}{c}{\textbf{(b) HDO}~\cite{xie2024rcvs}} \\
Method & Pub. & MS2R$\downarrow$ & feaCD$\downarrow$ & MI$\uparrow$ & MS-SSIM$\uparrow$ & SCD$\uparrow$ & VIF$\uparrow$ & Method & Pub. & MS2R$\downarrow$ & feaCD$\downarrow$ & MI$\uparrow$ & MS-SSIM$\uparrow$ & SCD$\uparrow$ & VIF$\uparrow$ \\
\cmidrule(lr){1-8}\cmidrule(lr){9-16}
TemCoCo & 25ICCV & 0.4788 & 1.7399 & 1.7303 & 0.6983 & 1.2894 & 0.2813 & TemCoCo & 25ICCV & 0.2415 & 1.7547 & 1.7907 & 0.6771 & 1.3308 & 0.2492 \\
UniVF & 25NIPS & \second{0.3535} & \second{1.4162} & \second{2.4668} & 0.7151 & \second{1.5290} & \second{0.4440} & UniVF & 25NIPS & \third{0.2269} & \best{1.5398} & \best{2.1947} & \third{0.6990} & \second{1.4936} & \best{0.3473} \\
CMVF & 26Inf.F & 0.3806 & 1.4704 & 1.9212 & \third{0.7210} & 1.3952 & 0.3280 & CMVF & 26Inf.F & 0.2546 & \third{1.5649} & 1.9799 & 0.6857 & 1.3688 & 0.3272 \\
VideoFusion & 26CVPR & 0.5874 & 1.7764 & 1.8031 & 0.7015 & 1.2283 & 0.2692 & VideoFusion & 26CVPR & 0.3203 & 1.7796 & 2.0326 & 0.6832 & 1.3214 & 0.2473 \\
SDMFusion & 26CVPR & 0.3741 & \third{1.4665} & 1.8443 & 0.7119 & \third{1.4748} & \third{0.4420} & SDMFusion & 26CVPR & \second{0.2187} & 1.5801 & 1.7241 & 0.6919 & \third{1.4511} & \second{0.3365} \\
DRFusion & 26ICML & 0.3758 & 1.6557 & \third{1.9767} & \best{0.7517} & 1.3959 & 0.3503 & DRFusion & 26ICML & 0.2359 & 1.7872 & 1.8577 & \best{0.7259} & 1.3713 & 0.2914 \\
USCFNet & 26TIP & \third{0.3630} & 1.6942 & 1.7668 & 0.6737 & 0.6396 & 0.2870 & USCFNet & 26TIP & 0.2316 & 1.7272 & \third{2.1218} & 0.6424 & 0.5770 & 0.2897 \\
\textbf{\method} & Ours & \best{0.3492} & \best{1.4038} & \best{2.5181} & \second{0.7229} & \best{1.6075} & \best{0.4443} & \textbf{\method} & Ours & \best{0.2134} & \second{1.5448} & \second{2.1300} & \second{0.7087} & \best{1.5649} & \third{0.3331} \\
\midrule
\multicolumn{8}{c}{\textbf{(c) M3SVD}~\cite{tang2026videofusion}} & \multicolumn{8}{c}{\textbf{(d) NOT-156}~\cite{sun2025not}} \\
Method & Pub. & MS2R$\downarrow$ & feaCD$\downarrow$ & MI$\uparrow$ & MS-SSIM$\uparrow$ & SCD$\uparrow$ & VIF$\uparrow$ & Method & Pub. & MS2R$\downarrow$ & feaCD$\downarrow$ & MI$\uparrow$ & MS-SSIM$\uparrow$ & SCD$\uparrow$ & VIF$\uparrow$ \\
\cmidrule(lr){1-8}\cmidrule(lr){9-16}
TemCoCo & 25ICCV & 0.1487 & 1.7903 & 2.4967 & 0.6211 & 1.5399 & 0.2886 & TemCoCo & 25ICCV & 0.6539 & 1.6868 & 1.6877 & 0.7135 & 1.4541 & 0.2305 \\
UniVF & 25NIPS & \third{0.1340} & \third{1.5955} & \second{2.8971} & \third{0.6344} & \second{1.7202} & \third{0.3819} & UniVF & 25NIPS & 0.3703 & \third{1.3631} & \third{2.3767} & 0.7287 & \second{1.5263} & \second{0.4184} \\
CMVF & 26Inf.F & 0.1365 & \best{1.4978} & \best{2.9278} & 0.6342 & 1.5795 & \best{0.4160} & CMVF & 26Inf.F & 0.3818 & \best{1.3312} & 2.1388 & \third{0.7324} & 1.4321 & 0.3653 \\
VideoFusion & 26CVPR & 0.1571 & 1.7755 & 2.6427 & 0.6325 & 1.5739 & 0.2860 & VideoFusion & 26CVPR & 0.8518 & 1.7539 & 1.9168 & 0.7068 & 1.4637 & 0.2165 \\
SDMFusion & 26CVPR & \second{0.1312} & 1.6197 & 2.3067 & 0.6314 & \third{1.7047} & \second{0.4025} & SDMFusion & 26CVPR & \third{0.3688} & 1.3741 & 1.7025 & 0.7253 & 1.3558 & \third{0.4142} \\
DRFusion & 26ICML & 0.1353 & 1.8052 & 1.8106 & \best{0.6399} & 1.4852 & 0.2572 & DRFusion & 26ICML & 0.3719 & 1.5692 & 1.9844 & \best{0.7659} & \third{1.4691} & 0.3661 \\
USCFNet & 26TIP & 0.1360 & 1.7011 & 2.3833 & 0.5656 & 0.9613 & 0.2891 & USCFNet & 26TIP & \best{0.3629} & 1.6381 & \best{2.4940} & 0.7110 & 0.6263 & 0.3153 \\
\textbf{\method} & Ours & \best{0.1299} & \second{1.5562} & \third{2.6481} & \second{0.6356} & \best{1.7350} & 0.3759 & \textbf{\method} & Ours & \second{0.3632} & \second{1.3384} & \second{2.4305} & \second{0.7427} & \best{1.6399} & \best{0.4252} \\
\bottomrule
\end{tabular*}
\end{table*}

%% file: tables/tracking_comparison.tex
\begin{table}[!t]
\centering\small
\caption{Object tracking on NOT-156.}
\label{tab:tracking}
\setlength{\tabcolsep}{1.5pt}
\renewcommand{\arraystretch}{1.05}
\begin{tabular*}{\columnwidth}{@{\extracolsep{\fill}}l *{5}{c}@{}}
\toprule
Method & {\fontsize{7.5}{9}\selectfont AUC$\uparrow$} & {\fontsize{7.5}{9}\selectfont DP@20$\uparrow$} & {\fontsize{7.5}{9}\selectfont NP@0.2$\uparrow$} & {\fontsize{7.5}{9}\selectfont SR@0.5$\uparrow$} & {\fontsize{7.5}{9}\selectfont SR@0.75$\uparrow$} \\
\midrule
TemCoCo & 49.53 & 59.02 & 53.67 & 57.00 & 38.73 \\
UniVF & 58.63 & 70.62 & 66.34 & 68.89 & \third{53.86} \\
CMVF & 59.03 & 71.61 & 66.35 & 69.11 & 52.48 \\
VideoFusion & 53.93 & 66.69 & 60.70 & 62.60 & 45.87 \\
SDMFusion & \third{59.69} & \third{72.40} & \third{66.90} & \third{70.05} & 52.35 \\
DRFusion & \second{60.52} & \second{73.05} & \second{67.50} & \second{70.36} & \second{54.08} \\
USCFNet & 49.48 & 59.88 & 54.82 & 57.45 & 39.40 \\
\textbf{\method} & \best{60.57} & \best{73.51} & \best{68.46} & \best{71.16} & \best{55.17} \\
\bottomrule
\end{tabular*}
\end{table}

%% file: tables/ablation.tex
\begin{table}[t]
\centering\fontsize{7.5}{9}\selectfont
\caption{Ablation study on VTMOT.}
\label{tab:ablation}
\setlength{\tabcolsep}{1.6pt}
\begin{tabular*}{\columnwidth}{@{\extracolsep{\fill}}l *{6}{c}@{}}
\toprule
Variant & MS2R$\downarrow$ & feaCD$\downarrow$ & MI$\uparrow$ & MS-SSIM$\uparrow$ & SCD$\uparrow$ & VIF$\uparrow$ \\
\midrule
I. Frame-based & 0.3622 & 1.4189 & 2.3199 & 0.7183 & 1.5422 & 0.4352 \\
II. w/o TCI & 0.3564 & 1.4139 & 2.3763 & 0.7202 & 1.5691 & 0.4361 \\
III. w/o SSR & 0.3611 & 1.4303 & 2.2892 & 0.7227 & 1.5920 & 0.4245 \\
\midrule
IV. w/o Decomp. & 0.3583 & \third{1.4130} & 2.3771 & 0.7219 & \third{1.6154} & 0.4332 \\
V. Coarse only & \third{0.3538} & \second{1.4113} & 2.3840 & 0.7219 & 1.5483 & 0.4270 \\
VI. Detail only & 0.3736 & 1.6172 & 1.6644 & 0.6827 & 0.5183 & 0.3083 \\
\midrule
VII. Source match & 0.3555 & 1.4264 & 2.3018 & \second{0.7238} & 1.6102 & 0.4292 \\
VIII. w/o $a$ & \second{0.3523} & 1.4169 & \second{2.4694} & \best{0.7276} & \second{1.6389} & \third{0.4379} \\
IX. w/o $v$ & 0.3567 & 1.4164 & \third{2.4290} & 0.7228 & \best{1.6643} & \second{0.4441} \\
\midrule
\textbf{ChangeVF (Ours)} & \best{0.3492} & \best{1.4038} & \best{2.5181} & \third{0.7229} & 1.6075 & \best{0.4443} \\
\bottomrule
\end{tabular*}
\end{table}

%% file: supp/tables/multi_seed_results.tex
\begin{table}[!ht]
\centering\fontsize{8}{9.5}\selectfont
\caption{Training-seed results on VTMOT.}
\label{tab:seeds}
\setlength{\tabcolsep}{2.0pt}
\renewcommand{\arraystretch}{1.1}
\begin{tabular}{@{}c *{6}{c}@{}}
\toprule
Seed & MS2R$\downarrow$ & feaCD$\downarrow$ & MI$\uparrow$ & MS-SSIM$\uparrow$ & SCD$\uparrow$ & VIF$\uparrow$ \\
\midrule
42 & 0.3501 & 1.4077 & 2.5334 & 0.7187 & 1.6160 & 0.4518 \\
557 & 0.3475 & 1.4063 & 2.5599 & 0.7169 & 1.5852 & 0.4462 \\
2026 & 0.3525 & 1.4055 & 2.4981 & 0.7232 & 1.5783 & 0.4405 \\
2027 (Paper) & 0.3492 & 1.4038 & 2.5181 & 0.7229 & 1.6075 & 0.4443 \\
2028 & 0.3516 & 1.4106 & 2.5564 & 0.7247 & 1.6080 & 0.4435 \\
2029 & 0.3476 & 1.4026 & 2.5603 & 0.7230 & 1.6080 & 0.4445 \\
2030 & 0.3480 & 1.4010 & 2.5936 & 0.7222 & 1.5805 & 0.4440 \\
\midrule
\rowcolor{defaultgray}
\textbf{Mean} & 0.3495 & 1.4054 & 2.5457 & 0.7217 & 1.5976 & 0.4450 \\
\rowcolor{defaultgray}
\textbf{Var. ($10^{-6}$)} & 3.99 & 10.58 & 999.24 & 7.84 & 244.90 & 11.87 \\
\bottomrule
\end{tabular}
\end{table}

%% file: supp/tables/model_complexity.tex
\begin{table}[!ht]
\centering\fontsize{8}{9.5}\selectfont
\caption{Model complexity on the VTMOT test set.}
\label{tab:complexity}
\setlength{\tabcolsep}{9pt}
\renewcommand{\arraystretch}{1.1}
\begin{tabular}{@{}lcc@{}}
\toprule
Method & Params (M)$\downarrow$ & GFLOPs/frame$\downarrow$ \\
\midrule
CMVF & 0.193 & 117.994 \\
UniVF & 9.158 & 4522.436 \\
TemCoCo & 19.213 & 1136.734 \\
VideoFusion & 6.751 & 549.008 \\
USCFNet & 36.696 & 165.654 \\
SDMFusion & 839.803 & 1779.034 \\
DRFusion & 112.690 & 17235.150 \\
\rowcolor{defaultgray}
\textbf{ChangeVF (Ours)} & \textbf{0.208} & \textbf{331.383} \\
\bottomrule
\end{tabular}
\end{table}

%% file: supp/tables/decomposition_operator.tex
\begin{table}[t]
\centering\fontsize{8}{9.5}\selectfont
\caption{Decomposition operators on VTMOT.}
\label{tab:operator}
\setlength{\tabcolsep}{1.5pt}
\renewcommand{\arraystretch}{1.1}
\begin{tabular}{@{}l *{6}{c}@{}}
\toprule
Operator & MS2R$\downarrow$ & feaCD$\downarrow$ & MI$\uparrow$ & MS-SSIM$\uparrow$ & SCD$\uparrow$ & VIF$\uparrow$ \\
\midrule
Average pooling & 0.3508 & 1.4005 & 2.4946 & 0.7235 & 1.6319 & 0.4463 \\
FFT & 0.3478 & 1.4158 & 2.5577 & 0.7034 & 1.6091 & 0.4221 \\
\rowcolor{defaultgray}
\textbf{Gaussian (Default)} & 0.3492 & 1.4038 & 2.5181 & 0.7229 & 1.6075 & 0.4443 \\
\bottomrule
\end{tabular}
\end{table}

%% file: supp/tables/gaussian_parameters.tex
\begin{table}[t]
\centering\fontsize{8}{9.5}\selectfont
\caption{Gaussian parameters on VTMOT.}
\label{tab:gaussian}
\setlength{\tabcolsep}{2.0pt}
\renewcommand{\arraystretch}{1.1}
\begin{tabular}{@{}l *{6}{c}@{}}
\toprule
$(k,\sigma)$ & MS2R$\downarrow$ & feaCD$\downarrow$ & MI$\uparrow$ & MS-SSIM$\uparrow$ & SCD$\uparrow$ & VIF$\uparrow$ \\
\midrule
$(3,1.0)$ & 0.3502 & 1.4089 & 2.5247 & 0.7207 & 1.6516 & 0.4452 \\
$(5,0.5)$ & 0.3557 & 1.4154 & 2.4521 & 0.7223 & 1.5506 & 0.4348 \\
$(5,1.5)$ & 0.3509 & 1.4073 & 2.5177 & 0.7245 & 1.6090 & 0.4417 \\
$(7,1.0)$ & 0.3525 & 1.4068 & 2.4969 & 0.7235 & 1.5980 & 0.4412 \\
\rowcolor{defaultgray}
\textbf{$(5,1.0)$ (Default)} & 0.3492 & 1.4038 & 2.5181 & 0.7229 & 1.6075 & 0.4443 \\
\bottomrule
\end{tabular}
\end{table}

%% file: supp/tables/branch_assignment.tex
\begin{table}[t]
\centering\fontsize{8}{9.5}\selectfont
\caption{Branch assignments on VTMOT.}
\label{tab:assignment}
\setlength{\tabcolsep}{0.85pt}
\renewcommand{\arraystretch}{1.1}
\begin{tabular}{@{}l *{6}{c}@{}}
\toprule
Coarse / detail & MS2R$\downarrow$ & feaCD$\downarrow$ & MI$\uparrow$ & MS-SSIM$\uparrow$ & SCD$\uparrow$ & VIF$\uparrow$ \\
\midrule
GCCA/GCCA & 0.3494 & 1.4107 & 2.5474 & 0.7252 & 1.5754 & 0.4383 \\
SDRA/SDRA & 0.3490 & 1.3995 & 2.5381 & 0.7203 & 1.5332 & 0.4552 \\
SDRA/GCCA & 0.3500 & 1.4018 & 2.6079 & 0.7181 & 1.5509 & 0.4306 \\
\rowcolor{defaultgray}
\textbf{GCCA/SDRA (Ours)} & 0.3492 & 1.4038 & 2.5181 & 0.7229 & 1.6075 & 0.4443 \\
\bottomrule
\end{tabular}
\end{table}

%% file: supp/tables/branch_operations.tex
\begin{table}[t]
\centering\fontsize{8}{9.5}\selectfont
\caption{Alternative branch operations on VTMOT.}
\label{tab:branches}
\setlength{\tabcolsep}{1.75pt}
\renewcommand{\arraystretch}{1.1}
\begin{tabular}{@{}l *{6}{c}@{}}
\toprule
Variant & MS2R$\downarrow$ & feaCD$\downarrow$ & MI$\uparrow$ & MS-SSIM$\uparrow$ & SCD$\uparrow$ & VIF$\uparrow$ \\
\midrule
Two-MLP coarse & 0.3501 & 1.4060 & 2.5255 & 0.7227 & 1.6105 & 0.4272 \\
Simple gating & 0.3495 & 1.4023 & 2.5338 & 0.7221 & 1.5937 & 0.4448 \\
w/o sign pairing & 0.3497 & 1.4049 & 2.5245 & 0.7221 & 1.5909 & 0.4434 \\
Ordinary attention & 0.3509 & 1.4121 & 2.5160 & 0.7253 & 1.6046 & 0.4402 \\
\rowcolor{defaultgray}
\textbf{ChangeVF (Ours)} & 0.3492 & 1.4038 & 2.5181 & 0.7229 & 1.6075 & 0.4443 \\
\bottomrule
\end{tabular}
\end{table}

%% file: supp/tables/ssr_weights.tex
\begin{table}[t]
\centering\fontsize{8}{9.5}\selectfont
\caption{Velocity-to-acceleration ratios in SSR on VTMOT.}
\label{tab:weights}
\setlength{\tabcolsep}{3.25pt}
\renewcommand{\arraystretch}{1.1}
\begin{tabular}{@{}l *{6}{c}@{}}
\toprule
Ratio & MS2R$\downarrow$ & feaCD$\downarrow$ & MI$\uparrow$ & MS-SSIM$\uparrow$ & SCD$\uparrow$ & VIF$\uparrow$ \\
\midrule
\rowcolor{defaultgray}
\textbf{1:1 (Default)} & 0.3492 & 1.4038 & 2.5181 & 0.7229 & 1.6075 & 0.4443 \\
1:2 & 0.3518 & 1.4025 & 2.5119 & 0.7223 & 1.5778 & 0.4407 \\
2:1 & 0.3530 & 1.4115 & 2.5180 & 0.7254 & 1.6230 & 0.4418 \\
1:5 & 0.3517 & 1.4045 & 2.4870 & 0.7214 & 1.6077 & 0.4435 \\
5:1 & 0.3514 & 1.4072 & 2.5468 & 0.7237 & 1.5958 & 0.4416 \\
\bottomrule
\end{tabular}
\end{table}

%% file: supp/tables/ssr_coefficient_sharing.tex
\begin{table}[t]
\centering\fontsize{8}{9.5}\selectfont
\caption{Coefficient sharing in SSR on VTMOT.}
\label{tab:ssr-sharing}
\setlength{\tabcolsep}{2.1pt}
\renewcommand{\arraystretch}{1.1}
\begin{tabular}{@{}l *{6}{c}@{}}
\toprule
Coefficients & MS2R$\downarrow$ & feaCD$\downarrow$ & MI$\uparrow$ & MS-SSIM$\uparrow$ & SCD$\uparrow$ & VIF$\uparrow$ \\
\midrule
Independent $v/a$ & 0.3533 & 1.4126 & 2.4727 & 0.7242 & 1.6160 & 0.4405 \\
\rowcolor{defaultgray}
\textbf{Shared (Default)} & 0.3492 & 1.4038 & 2.5181 & 0.7229 & 1.6075 & 0.4443 \\
\bottomrule
\end{tabular}
\end{table}

%% file: supp/tables/ssr_coefficient_bounds.tex
\begin{table}[t]
\centering\fontsize{8}{9.5}\selectfont
\caption{Lower bounds on SSR coefficients on VTMOT.}
\label{tab:ssr-bounds}
\setlength{\tabcolsep}{3.3pt}
\renewcommand{\arraystretch}{1.1}
\begin{tabular}{@{}l *{6}{c}@{}}
\toprule
Lower bound & MS2R$\downarrow$ & feaCD$\downarrow$ & MI$\uparrow$ & MS-SSIM$\uparrow$ & SCD$\uparrow$ & VIF$\uparrow$ \\
\midrule
\rowcolor{defaultgray}
\textbf{0 (Default)} & 0.3492 & 1.4038 & 2.5181 & 0.7229 & 1.6075 & 0.4443 \\
0.01 & 0.3513 & 1.4065 & 2.5170 & 0.7249 & 1.5947 & 0.4392 \\
0.05 & 0.3526 & 1.4075 & 2.4804 & 0.7241 & 1.6139 & 0.4420 \\
0.10 & 0.3556 & 1.4137 & 2.4420 & 0.7284 & 1.6405 & 0.4383 \\
\bottomrule
\end{tabular}
\end{table}